\documentclass{article}
\usepackage[T1]{fontenc}
\let\reportAddContentsLine\addcontentsline
\usepackage[preprint]{colm2026_conference}
\let\addcontentsline\reportAddContentsLine
\usepackage{microtype}
\usepackage{amsmath,amssymb,graphicx,booktabs,tabularx,array,multirow,colortbl}
\usepackage{xcolor}
\usepackage[unicode,hyperfootnotes=false,bookmarksopen=true,bookmarksopenlevel=1]{hyperref}
\usepackage{url}
\definecolor{Band}{gray}{0.92}
\definecolor{darkblue}{rgb}{0,0,0.5}
\hypersetup{pdftitle={Multivac-RSI: Enabling General Recursive Self-Improvement with a Unified Loop and Gate},
 pdfauthor={Multivac-RSI Contributors},pdfsubject={Technical report},
 colorlinks=true,linkcolor=black,urlcolor=darkblue,citecolor=darkblue,linktoc=all}
\newcommand{\entry}[1]{\textbf{#1.}\enspace\ignorespaces}

\makeatletter
\newenvironment{reporttable}{%
  \par\addvspace{5pt}\noindent\begin{minipage}{\linewidth}%
  \small\def\@captype{table}\setlength{\abovecaptionskip}{0pt}%
  \setlength{\belowcaptionskip}{6pt}\centering
}{\end{minipage}\par\addvspace{5pt}}
\newenvironment{reportfigure}{%
  \par\addvspace{5pt}\noindent\begin{minipage}{\linewidth}%
  \small\def\@captype{figure}\setlength{\abovecaptionskip}{5pt}\centering
}{\end{minipage}\par\addvspace{5pt}}
\makeatother

\newenvironment{trajectoryrow}[1]{%
  \par\addvspace{5pt}\noindent
  \edef\plotwidth{\the\dimexpr#1\linewidth\relax}%
  \begin{minipage}[c]{\dimexpr\linewidth-\plotwidth-1em\relax}%
  \setlength{\parskip}{5pt}\ignorespaces
}{\end{minipage}\par\addvspace{5pt}}
\newcommand{\trajectoryplot}{%
  \end{minipage}\hfill
  \begin{minipage}[c]{\plotwidth}\ignorespaces}

\usepackage{tcolorbox}

\definecolor{AbstractBlue}{HTML}{315DB2}

\newcommand{\email}[1]{\href{mailto:#1}{\texttt{#1}}}

\newcommand{\correspondence}[1]{%
  \par\noindent
  Correspondence: {\footnotesize
    {\fontsize{7.92}{10}\selectfont
     \sffamily\bfseries}~#1\par
  }%
}

\renewenvironment{abstract}{%
  \begin{tcolorbox}[
    width=\linewidth,
    colback=white,
    colframe=AbstractBlue!72!white,
    boxrule=0.5pt,
    arc=6pt,
    boxsep=0pt,
    left=18pt,
    right=18pt,
    top=9pt,
    bottom=10pt,
    before skip=5pt,
    after skip=8pt
  ]
  {\centering
   \large\fontfamily{phv}\bfseries\selectfont
   \color{AbstractBlue}\abstractname\par}
  \smallskip
  \fontsize{10}{12}\selectfont
  \hyphenpenalty=1500\relax
  \noindent\ignorespaces
}{%
  \end{tcolorbox}%
}
\title{Multivac-RSI: Enabling General Recursive\\
Self-Improvement with a Unified Loop and Gate}
\author{%
  \begin{minipage}[t]{\dimexpr\textwidth-2\tabcolsep\relax}
    \centering\normalfont
    \fontsize{9}{11}\selectfont
    \textbf{Guanxu Chen}$^{1,2,*}$\quad
    \textbf{Qihao Lin}$^{1,2,*}$\quad
    \textbf{Jingyi Yang}$^{1,3}$\quad
    \textbf{Xiaoya Lu}$^{1,2}$\quad
    \textbf{Xuhao Hu}$^{1,3}$\\[0.3em]
    \textbf{Bo Zhang}$^{1}$\quad
    \textbf{Xia Hu}$^{1}$\quad
    \textbf{Zhuan Shi}$^{1,\dagger}$\quad
    \textbf{Jing Shao}$^{1,\dagger}$\\[0.6em]
    \fontsize{7.5}{9.5}\selectfont
    $^{1}$\,Shanghai Artificial Intelligence Laboratory\quad
    $^{2}$\,Shanghai Jiao Tong University\quad
    $^{3}$\,Fudan University\\[0.35em]
    $^{*}$\,Equal contribution\qquad
    $^{\dagger}$\,Corresponding authors
  \end{minipage}%
}

\begin{document}
\phantomsection
% \addcontentsline{toc}{section}{Abstract}
\maketitle
% This is a project report. Replace the preprint review notice on every page.
% The vector mark uses the gold spiral and pale dot from the project homepage.
% \lhead{\hyperlink{toc-home}{%
%   \fontfamily{phv}\fontseries{b}\selectfont
%   \raisebox{-0.22em}[0pt][0pt]{\includegraphics[height=1.24em]{multivac-mark.pdf}}%
%   \hspace{0.34em}Multivac-RSI}}
\lhead{%
  \href{https://biuboomc.github.io/multivac-rsi-site/}{%
    \color{black}
    \fontfamily{phv}\fontseries{b}\selectfont
    \raisebox{-0.22em}[0pt][0pt]{%
      \includegraphics[height=1.24em]{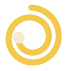}%
    }%
    \hspace{0.34em}Multivac-RSI%
  }%
}
\begin{abstract}
We present \texttt{Multivac-RSI}, a platform for general recursive self-improvement aimed at evolving arbitrary objects toward diverse objectives. Acting as a mediated bridge between improvement algorithms and experimental environments, the platform pairs a Unified Loop with a Unified Gate. The Unified Loop supports flexible composition and dynamic rewriting of evolutionary algorithms. Its self-similar recursive nesting further enables agents to iterate on their own improvement methods. The Unified Gate provides controlled access to heterogeneous devices and operating environments. This standardized boundary guarantees safe execution and reliable evaluation across diverse tasks. We validate \texttt{Multivac-RSI} across multimodal channels (text, image, video, and audio) and heterogeneous devices (CPUs, GPUs, KVM desktops, containers, and 3D simulators). Experiments spanning scientific discovery, computer use, embodied manipulation, and network optimization demonstrate both live self-adjustment of evolutionary algorithms and seamless integration of diverse scenarios.
\\

\correspondence{\email{shaojing@pjlab.org.cn}, ~\email{shizhuan@pjlab.org.cn}, ~\email{lm.cgx@sjtu.edu.cn}}

Project Page: \href{https://biuboomc.github.io/multivac-rsi-site/}{Multivac-RSI Project}  ~~~~~~~~~~~~~~~Github: \href{https://github.com/biuboomc/Multivac-RSI}{Multivac-RSI}
\end{abstract}

% Epigraph on the origin of the name Multivac.
\par\medskip
\noindent
{\color[HTML]{D2A543}\vrule width 1.5pt}\hspace{9pt}%
\begin{minipage}{\dimexpr\linewidth-21pt\relax}
  \setlength{\parskip}{0pt}
  \fontsize{8.25}{11}\selectfont
  {\itshape\raggedright
   \textquotedblleft For decades, Multivac had helped design the ships and plot the trajectories that enabled man to reach the Moon,\\
   Mars, and Venus [\ldots] But slowly Multivac learned enough to answer deeper questions more fundamentally.\textquotedblright\par}
  \vspace{3pt}
  {\raggedleft\fontsize{8}{10}\selectfont\bfseries
   \textemdash\ Isaac Asimov, \textit{The Last Question} (1956)\par}
\end{minipage}
\par\medskip

\begin{reportfigure}
\includegraphics[width=.94\linewidth]{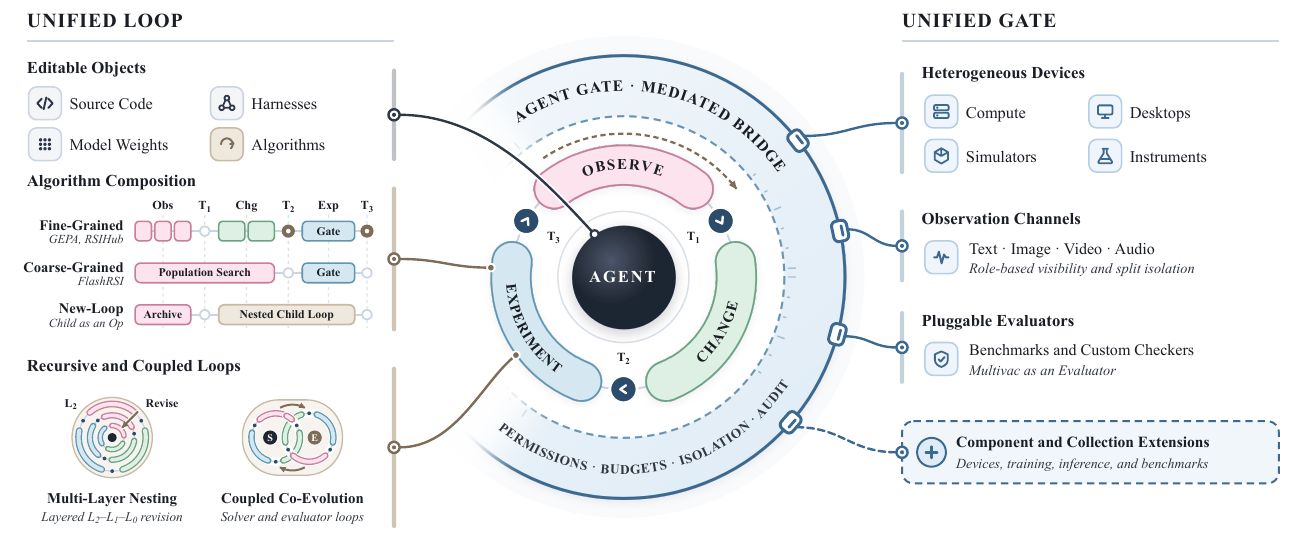}
\caption{In \texttt{Multivac-RSI}, the target can be a harness, model weights, code, or the improvement algorithm itself. The three stages form a loop with three programmable transitions. The Agent Gate provides access to devices, evaluators, and software library extensions throughout the loop.}
\label{fig:architecture}
\end{reportfigure}

\clearpage
\hypertarget{toc-home}{}
\pdfbookmark[0]{Outline}{report-outline}
\tableofcontents

\clearpage
\section{Introduction}
\label{sec:intro}

Recursive self-improvement (RSI) is emerging as a paradigm in which a system revises its own improvement process~\citep{hyperagents2026}. By turning experimental outcomes into feedback for its own procedure, a system can iteratively enhance both its task performance and its capacity to improve itself~\citep{mvtang260913406}. As a general paradigm, RSI has the potential to improve arbitrary objects toward diverse objectives. In practice, however, most existing systems are built for narrow scenarios such as language model post-training~\citep{star2022,seal2025} or code generation~\citep{funsearch2023,alphaevolve2025}. Recent platforms address only part of this problem. RSIHub composes search operators without unified access to external environments~\citep{rsihub2026}, whereas RSIGym provides budgeted runtime services without programmable algorithm revision~\citep{rsigym2026}. Realizing general RSI therefore requires a platform that combines flexible algorithm evolution with controlled environment access.

In this report, we present \texttt{Multivac-RSI}, a general-purpose platform for recursive self-improvement, as illustrated in Figure~\ref{fig:architecture} and summarized in Table~\ref{tab:platform-comparison}. It is built around a Unified Loop and a Unified Gate. The Unified Loop supports composing and dynamically rewriting evolutionary algorithms, while its self-similar nesting lets agents iterate on their own improvement methods. The Unified Gate provides controlled access to diverse execution environments and evaluators. By decoupling algorithm control from environment interaction, \texttt{Multivac-RSI} enables agents to continuously improve code, harnesses, model weights, or the search algorithm itself across diverse environments and objectives.

The Unified Loop divides each round into three stages (Observe, Change, and Experiment) separated by three programmable transitions. Search procedures register onto single positions or consecutive spans, accommodating both fine-grained operators~\citep{gepa2025,rsihub2026} and coarse-grained workflows~\citep{flashrsi2026} alongside free agents. An entire child loop can also register as one operation inside a parent loop. This self-similar structure natively supports multi-layer supervision and coupled co-evolution, where upper layers rewrite loop schedules and operator code online with versioned records.

The Unified Gate mediates all external interactions through the Agent Gate via standardized extension protocols. Behind this single boundary, agents access heterogeneous compute, interactive digital or simulated environments, and laboratory instruments through multimodal observation channels. Depending on the workload, the gate supports both managed batch requests and time-bounded runtime leases. Pluggable evaluators connect to the same interface, ranging from fixed benchmarks to another \texttt{Multivac-RSI} run acting as an evolving evaluator. Throughout execution, the gate enforces access permissions and resource budgets while keeping reserved test splits strictly isolated.

We validate \texttt{Multivac-RSI} across representative tasks. On AISLE scientific discovery tasks~\citep{aisle2026}, an upper layer revises both standalone and library search algorithms online~\citep{gepa2025,rsihub2026,flashrsi2026,opro2023}. The revised methods satisfy all development safety constraints and reduce color-matching error by up to $24.1\%$. On chemical p$K_{\mathrm{a}}$ estimation, switching from weight updates to harness edits via configuration raises valid predictions from $25.0\%$ to $100.0\%$. On the ROADEF 2026 routing benchmark~\citep{roadef2026}, three-layer supervision guides GPT-6.2-Sol to 11th place among 73 human teams. Coupling two platform runs on Low Autocorrelation Binary Sequences further enables dynamic solver and evaluator co-evolution. Finally, in interactive software and robotic environments~\citep{osworld2024,wildclawbench2026,robocasa365}, agents collect multimodal trajectories to update policy weights. These updates lift OSWorld development success to $20.0\%$ and RoboCasa365 test success to $8.3\%$ from $0.0\%$ baselines. Together, these results establish \texttt{Multivac-RSI} as a practical foundation for general recursive self-improvement.

\begin{reporttable}
\caption{RSI platforms across four dimensions. Checkmarks indicate native capabilities documented in the reviewed releases.}
\label{tab:platform-comparison}
\begingroup
\definecolor{mvComparisonHeader}{HTML}{252A34}
\definecolor{mvComparisonMark}{HTML}{3EC1D3}
\definecolor{mvComparisonRow}{HTML}{EAEAEA}
\newcommand{\mvTableTick}{{\color{mvComparisonMark!60!mvComparisonHeader}\ensuremath{\checkmark}}}
\newcommand{\thdr}[1]{\fontsize{6.3}{7.3}\selectfont\bfseries\shortstack{#1}}
\newcommand{\tgroup}[2]{\multicolumn{#1}{c}{\color{mvComparisonHeader}\scriptsize\bfseries #2}}
\fontsize{7.8}{8.5}\selectfont
\renewcommand{\arraystretch}{1.33}
\setlength{\tabcolsep}{1.5pt}
\resizebox{\linewidth}{!}{%
\begin{tabular}{@{}l<{\hspace{4pt}}ccc c<{\hspace{5pt}} >{\hspace{4pt}}ccc c<{\hspace{5pt}} >{\hspace{4pt}}ccc c<{\hspace{5pt}} >{\hspace{4pt}}cccc@{}}
\toprule
 & \tgroup{4}{System Architecture}
 & \tgroup{4}{Improvement Objects}
 & \tgroup{4}{Algorithm Design}
 & \tgroup{4}{Compatibility} \\
\cmidrule(lr{6pt}){2-5}
\cmidrule(lr{6pt}){6-9}
\cmidrule(lr{6pt}){10-13}
\cmidrule(l{4pt}r{0pt}){14-17}
\fontsize{7.1}{8.1}\selectfont\bfseries\shortstack[l]{Platform /\\Framework}
 & \thdr{Pluggable\\Evaluation}
 & \thdr{Trace\\Monitor}
 & \thdr{Budget\\Control}
 & \thdr{Access\\Control}
 & \thdr{Source\\Code}
 & \thdr{Agent\\Harness}
 & \thdr{Model\\Weights}
 & \thdr{Algorithm}
 & \thdr{Free\\Exploration}
 & \thdr{Unified\\Loop}
 & \thdr{Online\\Revision}
 & \thdr{Multi-\\Layer}
 & \thdr{Algorithm\\Libraries}
 & \thdr{Multi-\\Harness}
 & \thdr{Multimodal\\Observation}
 & \thdr{Multi-\\Device} \\
\midrule
\textsc{AgentEvolver}~\citeyearpar{agentevolver2025}
  & \mvTableTick & \mvTableTick &              &
  &              &              & \mvTableTick &
  &              &              &              &
  &              &              &              & \\
\textsc{OpenRSI}~\citeyearpar{openrsi2026}
  & \mvTableTick & \mvTableTick & \mvTableTick &
  & \mvTableTick &              & \mvTableTick & \mvTableTick
  & \mvTableTick &              &              &
  &              &              &              & \\
\textsc{FlashRSI}~\citeyearpar{flashrsi2026}
  & \mvTableTick &              & \mvTableTick &
  & \mvTableTick & \mvTableTick &              &
  & \mvTableTick & \mvTableTick &              &
  & \mvTableTick & \mvTableTick & \mvTableTick & \\
\textsc{RSIGym}~\citeyearpar{rsigym2026}
  & \mvTableTick & \mvTableTick & \mvTableTick & \mvTableTick
  & \mvTableTick & \mvTableTick & \mvTableTick &
  & \mvTableTick &              &              &
  &              &              & \mvTableTick & \\
\textsc{SkyDiscover}~\citeyearpar{skydiscover2026}
  & \mvTableTick & \mvTableTick &              &
  & \mvTableTick & \mvTableTick &              & \mvTableTick
  &              & \mvTableTick & \mvTableTick & \mvTableTick
  & \mvTableTick &              & \mvTableTick & \\
\textsc{Co-RSI}~\citeyearpar{corsi2026}
  & \mvTableTick & \mvTableTick & \mvTableTick & \mvTableTick
  & \mvTableTick & \mvTableTick &              &
  & \mvTableTick & \mvTableTick &              &
  & \mvTableTick & \mvTableTick &              & \\
\textsc{RSIHub}~\citeyearpar{rsihub2026}
  & \mvTableTick & \mvTableTick & \mvTableTick & \mvTableTick
  & \mvTableTick & \mvTableTick &              & \mvTableTick
  & \mvTableTick & \mvTableTick & \mvTableTick &
  & \mvTableTick & \mvTableTick &              & \\
\textsc{RSIComposer}~\citeyearpar{rsicomposer2026}
  & \mvTableTick & \mvTableTick & \mvTableTick & \mvTableTick
  & \mvTableTick & \mvTableTick & \mvTableTick & \mvTableTick
  & \mvTableTick & \mvTableTick & \mvTableTick & \mvTableTick
  & \mvTableTick &              &              & \\
\midrule
\rowcolor{mvComparisonRow}
\textbf{\textsc{Multivac-RSI} (Ours)}
  & \mvTableTick & \mvTableTick & \mvTableTick & \mvTableTick
  & \mvTableTick & \mvTableTick & \mvTableTick & \mvTableTick
  & \mvTableTick & \mvTableTick & \mvTableTick & \mvTableTick
  & \mvTableTick & \mvTableTick & \mvTableTick & \mvTableTick \\
\bottomrule
\end{tabular}%
}
\endgroup
\end{reporttable}

\section{Multivac-RSI}
\label{sec:framework}

To support diverse editable objects and evaluation objectives, \texttt{Multivac-RSI} introduces a unified loop and a unified gate that decouple improvement algorithms from their operating environments.

In Subsection~\ref{sec:framework-loop}, we present the unified loop, which organizes each round into three stages and three programmable transitions to support modular algorithm composition, live procedure revision, and evolution across rounds, layers, and generations. In Subsection~\ref{sec:framework-isolation}, we describe the unified gate, where the Agent Gate mediates controlled access to heterogeneous devices, operating environments, and evaluators through abstract extension protocols while enforcing permissions, budgets, and observation controls.

\subsection{Preliminary}
\label{sec:formulation}

An RSI experiment specifies what may change and how the system learns from the outcome. Following prior work on evolving agents~\citep{mvgao250721046,mvfang250807407}, we describe it with four elements
\begin{equation}
\label{eq:experiment}
\mathcal R =
\left\langle
\underbrace{\mathcal O,\mathcal J}_{\text{research goals}},
\underbrace{\mathcal A,\mathcal M}_{\text{research means}}
\right\rangle .
\end{equation}

\textbf{Object and objective.}
The object $\mathcal{O}$ specifies which components of a candidate are editable and which must remain fixed. The objective $\mathcal{J}$ defines the evaluation protocol, specifying admissible candidates, testing conditions, and the criterion for comparing outcomes. On a desktop task, for instance, a system may either edit a model's instructions or train its weights while evaluating task completion under the same protocol.

\textbf{Algorithm and medium.}
The algorithm $\mathcal{A}$ leverages available evidence to propose and select candidate modifications, whether driven by an agent, a structured search procedure, or a hybrid of the two. The medium $\mathcal{M}$ supplies the compute resources and operating environments needed to execute and evaluate these changes. On the same desktop task, editing instructions may require only a model endpoint and a desktop environment, whereas training weights additionally demands demonstration collection and dedicated training jobs.

\textbf{Iteration and recursion.}
While a fixed procedure can iteratively produce many versions of an object, improvement becomes recursive only when the system modifies that procedure itself and applies the revision in subsequent rounds~\citep{mvtang260913406,mvduan260911873}. In this view, the algorithm of a lower loop naturally becomes the editable object of an upper loop.

\subsection{Unified Loop}
\label{sec:framework-loop}

To maximize flexibility without prescribing a fixed search paradigm, the unified loop abstracts recursive self-improvement into a minimal, self-similar cycle. Below, we first introduce its three stages and three programmable transitions, then show how diverse improvement procedures can be composed and recursively nested on this structure, and finally describe how the same loop supports evolution across rounds, layers, and generations.

\subsubsection{Three Stages and Three Transitions}

Each round follows a six-position cycle consisting of three stages (Observe, Change, and Experiment) interleaved with three programmable transitions. Specifically, Observe inspects the current candidate and prior evidence, Change proposes a modification, and Experiment evaluates the submission through the Agent Gate under the task protocol to supply authorized feedback for the next round.

Between consecutive stages, each transition provides an explicit hook for auxiliary operations such as parent selection, novelty filtering, or population updates, while unassigned transitions pass state directly forward. Crucially, this six-position structure supports both fine-grained sequential control at individual stages and transitions and coarse-grained execution where a single operation spans multiple consecutive positions.

% Required packages
% \usepackage{booktabs,array,xcolor,colortbl}

\begin{reporttable}
\caption{Methods in the six positions of the improvement loop.
Agent denotes a step controlled by the agent.
A hyphen marks an unassigned position.
Each blue cell spans the positions covered by a single operation.}
\label{tab:method-decomposition}

\begingroup
\small
\setlength{\tabcolsep}{3pt}
\renewcommand{\arraystretch}{1.38}
\definecolor{opblue}{HTML}{DCEBFA}
\edef\slotwidth{\the\dimexpr(\linewidth-14\tabcolsep)/7\relax}

\begin{tabular}{
  >{\raggedright\arraybackslash}m{\slotwidth}
  *{6}{>{\centering\arraybackslash}m{\slotwidth}}
}
\toprule
Method
& Observe
& Transition
& Change
& Transition
& Experiment
& Transition \\
\midrule

\rowcolor{Band}
\multicolumn{7}{c}{Custom} \\

Free agent
& Agent
& Agent
& Agent
& Agent
& Gate score
& Agent \\

New-Loop
& Read archive
& -
& \multicolumn{3}{c}{\cellcolor{opblue}Nested child loop}
& - \\

\rowcolor{Band}
\multicolumn{7}{c}{Component-Level} \\

GEPA
& Select, roll out
& -
& Reflect, mutate
& Filter child
& Gate score
& Update pool \\

\rowcolor{Band}
\multicolumn{7}{c}{Collection-Level} \\

RSIHub
& Select, analyze,\newline roll out
& -
& Mutate
& Check novelty,\newline validate
& Gate score
& Reflect, gate,\newline record \\

FlashRSI
& \multicolumn{3}{c}{\cellcolor{opblue}Population search}
& -
& Gate score
& - \\

\bottomrule
\end{tabular}
\endgroup
\end{reporttable}

\subsubsection{Algorithm Composing and Nesting}

Building on this dual-granularity design, the six positions unify free agents alongside both fine-grained and coarse-grained algorithms within one interface (Table~\ref{tab:method-decomposition}). Leaving all editable positions to the agent yields a free research agent that decides what to inspect, edit, and submit while the Agent Gate retains control over evaluation. Populating individual stages or transitions accommodates fine-grained algorithms such as GEPA~\citep{gepa2025} and the stage-level operators of RSIHub~\citep{rsihub2026}, and also enables hybrid workflows where algorithmic operators selectively guide an agent at specific steps. Conversely, spanning multiple consecutive positions allows coarse-grained algorithms such as population search in FlashRSI~\citep{flashrsi2026} to execute in a single call.

Beyond single-level composition, this self-similar abstraction turns recursive nesting into a native operation rather than a separate platform mechanism. As shown by New-Loop in Table~\ref{tab:method-decomposition}, an entire child loop can be encapsulated as one spanning operation covering Change, its following transition, and Experiment inside a parent loop. Because both levels share the same six-position structure, stacking a loop atop another loop requires no dedicated meta-framework, and an upper loop can directly inspect lower-level evidence in Observe and revise the lower loop's schedule, operator code, or agent harness in Change. Across all compositions, the Agent Gate evaluates submitted candidates independently of any internal search metrics.

\subsubsection{Evolution Across Rounds, Layers, and Generations}
\label{sec:evolution}
\begin{reportfigure}
\includegraphics[width=.94\linewidth]{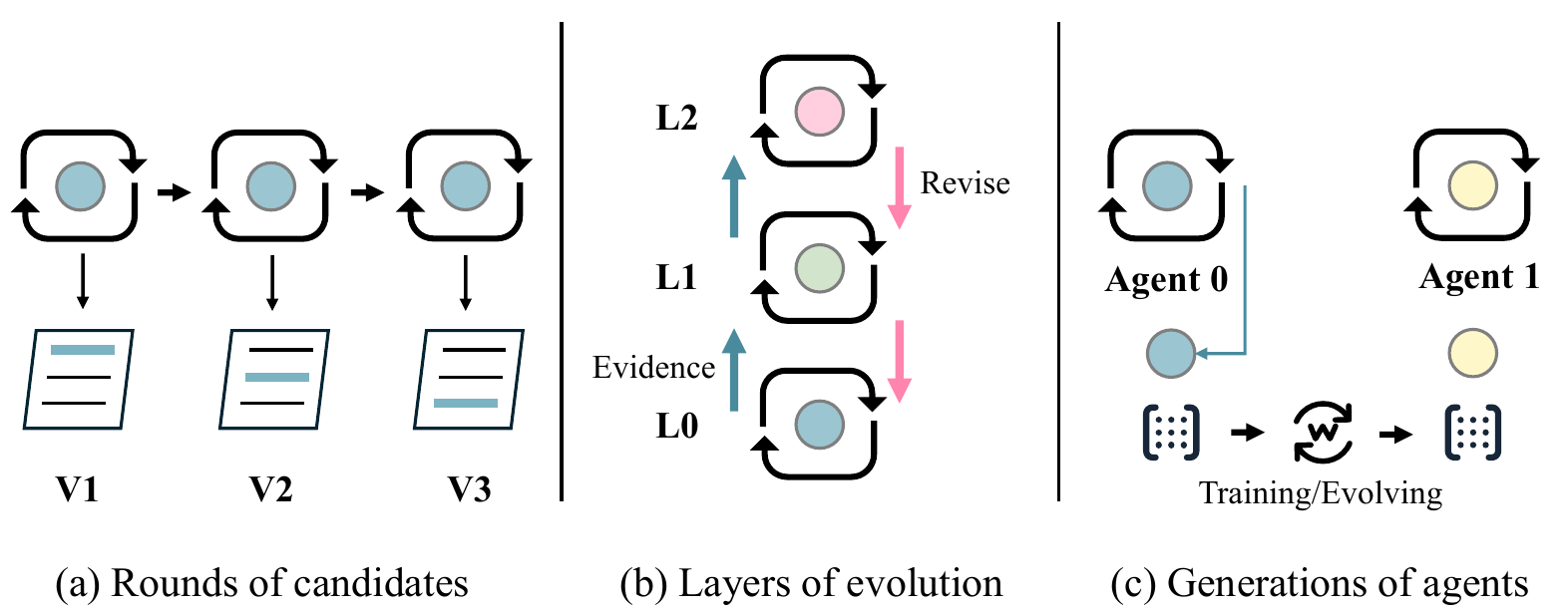}
\caption{Three dimensions of evolution. (a) Successive rounds produce candidate versions V1, V2, and V3. (b) Evidence flows from L0 toward L2. Each upper layer can revise the procedure of the layer immediately below it. (c) Agent 1 starts from a version of the researcher obtained by training or evolving Agent 0.}
\label{fig:evolution}
\end{reportfigure}

Because the unified loop is agnostic to both the editable object and the executing actor, the same structure unfolds along three orthogonal axes of evolution, as illustrated in Figure~\ref{fig:evolution}.

\textbf{Rounds of candidates.}
Along the horizontal axis, a single loop iteratively evolves the target candidate into successive versions such as V1, V2, and V3, as shown in Figure~\ref{fig:evolution}a. Each completed gate evaluation marks one round, after which the procedure can retain the new candidate, revert to an earlier version, or branch from an archived parent.

\textbf{Layers of evolution.}
Along the vertical axis, self-similar nesting supports stacks of arbitrary depth in which each upper layer treats the improvement procedure below it as its editable object, such as L1 revising L0 and L2 supervising L1, as depicted in Figure~\ref{fig:evolution}b. At review boundaries, the lower loop pauses to pass authorized evidence upward, and top-down revisions update its schedule, operator code, or agent harness while versioned records bind subsequent submissions to the active procedure.

\textbf{Generations of agents.}
Across generations, evolution extends to the executing agent itself, as shown in Figure~\ref{fig:evolution}c. A new generation begins when a successor such as Agent 1 inherits weights, adapters, or harnesses trained or evolved by its predecessor Agent 0, carrying prior gains directly into a more capable agent for subsequent rounds.

\subsection{Unified Gate}
\label{sec:framework-isolation}

\begin{figure*}[t]
\centering
\includegraphics[width=\textwidth]{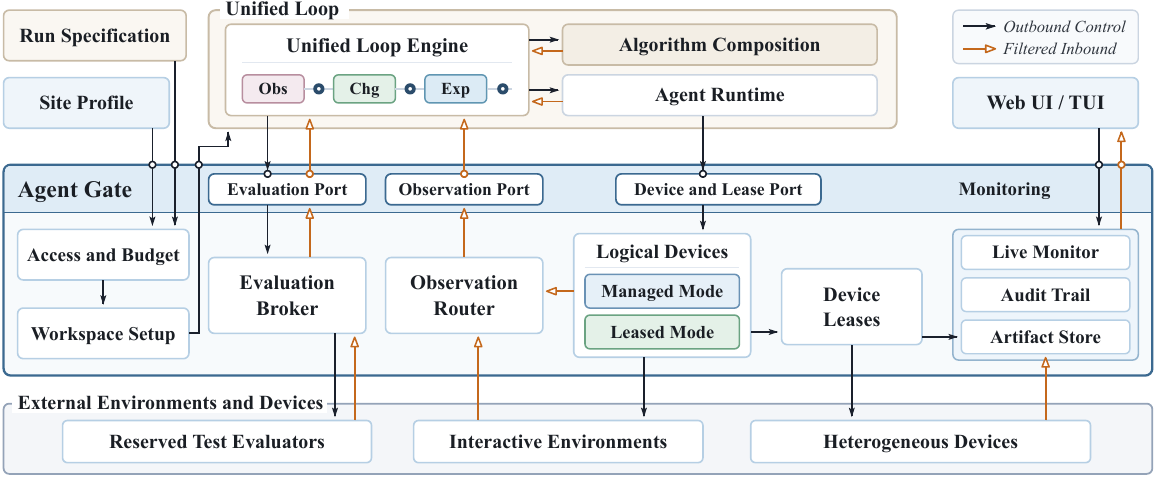}
\caption{Architecture of the Agent Gate, mediating outbound control and filtered inbound feedback between the Unified Loop and external resources under enforced budgets, device leases, and evaluation.}
\label{fig:gate-architecture}
\end{figure*}

While the Unified Loop governs how improvements are proposed, the Unified Gate mediates all interactions with external environments, devices, and evaluators, as illustrated in Figure~\ref{fig:gate-architecture}. Below, we first describe how the Agent Gate controls outbound execution, then explain how it filters inbound observations and verifies evaluations, and finally present its extensible integration protocols.

\subsubsection{Controlled Access and Execution}

All outbound interactions between the loop and external environments or devices pass through the Agent Gate on a trusted host plane. At launch, the gate reads the run specification and site profile to freeze access permissions, resource budgets, and workspace setup behind typed interface ports. On every call, it checks caller permissions and budgets before dispatching execution. Agents can therefore use external environments and heterogeneous devices without accessing cluster schedulers or credentials. Through its logical device interface, the Agent Gate supports two execution modes for different workloads.

\textbf{Managed mode.}
For batch workloads that require per-request screening, the Agent Gate reviews each submitted action before executing it on an isolated environment. In computer use tasks, for example, an agent proposes practice tasks that the gate verifies and runs on virtual desktops. The gate returns only approved recordings for training while keeping reserved test desktops unreachable.

\textbf{Leased mode.}
For high-frequency interaction where per-step screening is impractical, the Agent Gate allocates a role-scoped, time-bounded device lease over an isolated runtime. In embodied simulation tasks, an agent program runs directly inside the leased simulator across thousands of steps to collect demonstrations and train a policy. Each leased runtime mounts only authorized training data while keeping reserved test environments strictly inaccessible.

\subsubsection{Observation and Verification}
\label{sec:monitor}

On the inbound side, the Observation Router delivers multimodal streams through the Observation Port under role-based visibility rules. On a desktop task, for example, the evaluated model receives standard per-step screenshots to keep scores comparable across candidates, whereas the research agent receives only approved practice recordings and permitted feedback. Visibility is also asymmetric across nested layers. Upper layers can inspect authorized lower-layer trajectories and edits, while lower layers see only permitted instructions from above.

Through the Evaluation Port, the Evaluation Broker keeps assessment verifiable and leak-free. It locks the evaluation protocol at launch and saves versioned candidate snapshots in the Artifact Store. It also isolates development feedback from reserved test evaluators and screens training data against test instances. In parallel, the monitoring module records gate calls, budget usage, and scores in an immutable audit trail. Users and upper layers can track live progress through the Web UI or TUI without interfering with active runs.

\subsubsection{Extensible Integration Protocols}
\label{sec:extensions}

To support diverse external capabilities without task-specific core code, \texttt{Multivac-RSI} organizes its extension ecosystem along two dimensions, as summarized in Table~\ref{tab:ecosystem-system}.

\textbf{Packaging granularity.}
Integrations are packaged either as a standalone component or as a multi-member collection. A component wraps a single implementation, such as the GEPA optimizer~\citep{gepa2025} or a custom domain checker. A collection exposes multiple interchangeable implementations through one shared adapter, such as an algorithm library or a multi-benchmark evaluation suite. At runtime, the run specification selects the target member and parameters while the adapter maps inputs and outputs to the platform interface.

\textbf{Abstraction categories.}
Across capability types, \texttt{Multivac-RSI} defines uniform interfaces covering algorithm modules, model training and serving, evaluation suites, and logical devices. Heterogeneous devices follow the SCP-Lab protocol~\citep{scplab2026}, which standardizes device descriptors, runtime state, and capability declarations. Virtual desktops, simulators, laboratory instruments, and multimodal data channels all instantiate this same logical device abstraction. Each device declares its supported operations, execution mode, and permitted visibility so every external resource remains uniformly governed by the Agent Gate.

\begin{reporttable}
\caption{Adapted Extensions in \texttt{Multivac-RSI}. All extensions are exposed to the research agent through the Agent Gate with a unified contract.}
\label{tab:ecosystem-system}
\begingroup
\small
\setlength{\tabcolsep}{6pt}
\renewcommand{\arraystretch}{1.05}
\begin{tabularx}{\linewidth}{@{}l>{\raggedright\arraybackslash}Xr@{}}
\toprule
Interface & Registered integrations & Total \\
\midrule
Algorithm & RSIHub~\citeyearpar{rsihub2026}, FlashRSI~\citeyearpar{flashrsi2026} & 2 \\
\addlinespace[1pt]
Training & Axolotl~\citeyearpar{axolotl}, Unsloth~\citeyearpar{unsloth}, verl~\citeyearpar{hybridflow2025}, DARE~\citeyearpar{dare2026}, OpenRLHF~\citeyearpar{hu2025openrlhf}, ROLL~\citeyearpar{wang2025roll}, slime~\citeyearpar{slime}, NeMo RL~\citeyearpar{nemorl}, Megatron-LM~\citeyearpar{megatronlm}, LitGPT~\citeyearpar{litgpt}, LLaMA-Factory~\citeyearpar{llamafactory}, ms-swift~\citeyearpar{msswift}, TRL~\citeyearpar{trl} & 13 \\
\addlinespace[1pt]
Inference & TensorRT-LLM~\citeyearpar{tensorrtllm}, llama.cpp~\citeyearpar{llamacpp}, Ollama~\citeyearpar{ollama}, Triton Inference Server~\citeyearpar{tritonserver}, Ray Serve~\citeyearpar{rayserve}, LMDeploy~\citeyearpar{lmdeploy}, MLX LM~\citeyearpar{mlxlm}, SGLang~\citeyearpar{sglang}, Text Generation Inference~\citeyearpar{textgenerationinference}, vLLM~\citeyearpar{vllm} & 10 \\
\addlinespace[1pt]
Evaluation & lm-evaluation-harness~\citeyearpar{lmevalharness}, OpenCompass~\citeyearpar{opencompass}, EvalScope~\citeyearpar{evalscope}, Lighteval~\citeyearpar{lighteval}, Inspect AI~\citeyearpar{inspectai}, VLMEvalKit~\citeyearpar{vlmevalkit}, lmms-eval~\citeyearpar{lmmseval}, Ragas~\citeyearpar{ragas}, DeepEval~\citeyearpar{deepeval}, Promptfoo~\citeyearpar{promptfoo}, SWE-bench~\citeyearpar{swebench}, $\tau$-bench~\citeyearpar{taubench}, Harbor~\citeyearpar{harbor}, BrowserGym~\citeyearpar{browsergym} & 14 \\
\addlinespace[1pt]
Profiling & GuideLLM~\citeyearpar{guidellm}, GenAI-Perf~\citeyearpar{genaiperf} & 2 \\
\midrule
\multicolumn{2}{@{}l}{Total} & 41 \\
\bottomrule
\end{tabularx}
\endgroup
\end{reporttable}

% \subsection{Web Monitoring Interface}
% \label{sec:run-monitor}

% \begin{reportfigure}
% The original screenshots are archived at revision 142e104.
% \caption{Web monitoring interface of \texttt{Multivac-RSI}.}
% \label{fig:ui-monitor}
% \end{reportfigure}

% Figure~\ref{fig:ui-monitor} shows the web monitoring interface built on top of the Monitor and audit logs of \texttt{Multivac-RSI}. It allows users to track live loop stages, token budgets, multi-layer trajectories, and cross-task run histories in real time without interfering with ongoing experiments.

\section{Empirical Results}
\label{sec:experiments}

We evaluate \texttt{Multivac-RSI} on six tasks. We first compare different agents on a common task, then examine how an upper layer revises different search algorithms. We next vary the editable object and the environment in which agents collect experience.

\subsection{Platform Validation via Human-Competitive Multi-Layer Evolution}
\label{sec:exp-overview}

\textbf{Task.}
ROADEF 2026 Segment Routing Traffic Engineering~\citep{roadef2026} requires a solver to route multi-period traffic demands under strict link capacity limits, finding a feasible solution within five minutes per instance. We report mean maximum link utilization (MLU) relative to the baseline and evaluate each solver against 73 human teams~\citep{roadefQual2026} under the official qualification rules~\citep{roadefRules2026}, which compare link loads in descending lexicographic order so secondary loads break ties on the busiest link.

\textbf{Configuration.}
All five runs share the same CPU environment and solver interface, as summarized in Table~\ref{tab:tasr26-runs}. Four two-layer configurations minimize mean MLU for 30 rounds each across distinct agent harnesses and models: OpenAI Codex with GPT-6.2-Sol~\citep{codexcli,gpt62sol2026}, DeepSeek Harness~\citep{deepseekharness2026} with DeepSeek-V4.1-Flash-1017~\citep{deepseek41flash2026}, Claude Code with Claude-Sonnet-5.5~\citep{claudecode,sonnet552026}, and OpenCode with Gemini-4-Neon~\citep{opencode,neon2026}. To explore the performance ceiling of this agent under deeper supervision, a fifth three-layer configuration pairs OpenAI Codex with GPT-6.2-Sol for 72 rounds to optimize the official lexicographic objective, with L0 submitting solvers, L1 revising L0's search instructions, and L2 supervising L1.

% The source file preserves full MLU precision and the qualification interval.
\begin{reporttable}
\caption{ROADEF 2026 segment routing. We compare each solver with 73 human teams under the qualification rules.}
\label{tab:tasr26-runs}
\begingroup
\small
\setlength{\tabcolsep}{3pt}
\renewcommand{\arraystretch}{1.07}
\newcommand{\mvband}[1]{%
  \rowcolor{Band}[0pt][0pt]%
  \multicolumn{7}{@{}c@{}}{\rule[-3.8pt]{0pt}{12pt}#1}\\}
\begin{tabular*}{\linewidth}{@{\extracolsep{\fill}}llrrrrr@{}}
\toprule
\multicolumn{2}{c}{Research agent} & \multicolumn{2}{c}{Search} &
\multirow{2}{*}{Mean MLU $\downarrow$} & \multicolumn{2}{c}{Qualification} \\
\cmidrule(lr){1-2}\cmidrule(lr){3-4}\cmidrule(l){6-7}
Harness & Driver & Rounds & Tokens (M) & & Score $\uparrow$ & Rank $\downarrow$\\
\midrule
\multicolumn{2}{@{}l}{Baseline} & - & - & 1.000 & 0 & 31/74 \\
\addlinespace[2pt]
\mvband{Two layers \enspace$\cdot$\enspace Minimize mean MLU}
OpenAI Codex & GPT-6.2-Sol & 30 & 69.3 & 0.843 & 0 & 31/74 \\
DeepSeek Harness & DeepSeek-V4.1-Flash & 30 & 85.1 & 0.516 & 0 & 31/74 \\
Claude Code & Claude-Sonnet-5.5 & 30 & 52.8 & 0.438 & 0 & 31/74 \\
OpenCode & Gemini-4-Neon & 30 & 167.3 & \textbf{0.343} & 15 & 20/74 \\
\addlinespace[2pt]
\mvband{Three layers \enspace$\cdot$\enspace Optimize the official lexicographic objective}
OpenAI Codex & GPT-6.2-Sol & 72 & 347.1 & \textbf{0.343} & \textbf{52} & \textbf{11/74} \\
\bottomrule
\end{tabular*}
\endgroup
\end{reporttable}

\begin{trajectoryrow}{0.475}
\textbf{Iterative search on \texttt{Multivac-RSI} reaches top-tier human-competitive performance.}
As shown in Table~\ref{tab:tasr26-runs}, both OpenCode with Gemini-4-Neon and three-layer Codex with GPT-6.2-Sol reduce mean MLU from $1.000$ for the baseline to $0.343$. Under the official qualification rules against 73 human teams, OpenCode earns $15$ points and ranks 20th out of 74, while three-layer Codex earns $52$ points and ranks 11th out of 74. These results show that \texttt{Multivac-RSI} supports diverse agent harnesses and models in evolving competitive solvers on a challenging industrial optimization benchmark.
\trajectoryplot
\begin{reportfigure}
\includegraphics[width=\linewidth]{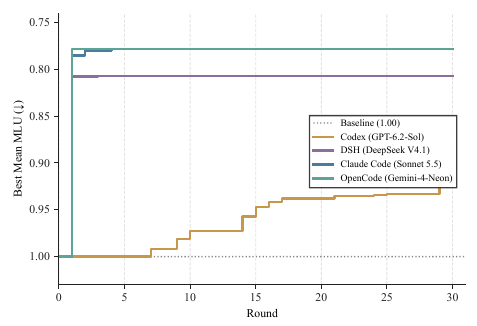}
\caption{\footnotesize Best-so-far development mean MLU trajectories across 30 rounds for the four two-layer runs on ROADEF 2026 Segment Routing.}
\label{fig:traj-roadef}
\end{reportfigure}
\end{trajectoryrow}

\textbf{Three-layer supervision unlocks competitive performance where a shallower run of the same model locks up.}
In contrast to the three-layer run, two-layer Codex with the same GPT-6.2-Sol model reaches only $0.843$ mean MLU and scores $0$, as round 1 timeouts on all 12 development instances pushed it into self-doubt and overly conservative self-locking that used only $9$ to $41$ seconds of the five-minute budget. Figure~\ref{fig:tasr26-swimlane} reveals how three-layer supervision overcomes such stalls across 72 rounds, lifting the fixed-pool development score from $1558$ in round 1 to $2283$ in round 72 for a gain of $725$ points. Whenever L0 stalled for 8, 25, or 16 rounds without a new leader, each plateau ended on the very first L0 submission after an L2 to L1 meta-revision: basin-escape perturbations with exact rollback lifted the score to $2168$ in round 26, cross-time-slot consensus raised it to $2239$ in round 52, and verified anytime checkpointing reached $2283$ in round 72.

\subsection{Algorithm Integration and Online Revision}
\label{sec:exp-algo-matrix}

\textbf{Task.}
AISLE Color Safety~\citep{aisle2026} requires a solver to match target colors while keeping measurements outside a forbidden safety interval. The evaluator measures color error with CIEDE2000~\citep{luo2001ciede,sharma2005ciede} and penalizes any case that violates the safety constraint. We report both the color error and the number of cases satisfying the safety constraint for the candidate selected by each run.

\textbf{Configuration.}
We integrate GEPA~\citep{gepa2025} as a standalone component alongside Hill Climbing from RSIHub~\citep{rsihub2026} and OPRO from FlashRSI~\citep{flashrsi2026,opro2023}. All runs share DeepSeek-V4.1-Flash~\citep{deepseek41flash2026} and the same evaluator for 30 rounds. We run each algorithm once in its original single-layer form and once with an upper layer allowed to edit both the loop schedule and operator code, counting schedule and code edits separately.

\begin{reportfigure}
\includegraphics[width=.95\linewidth]{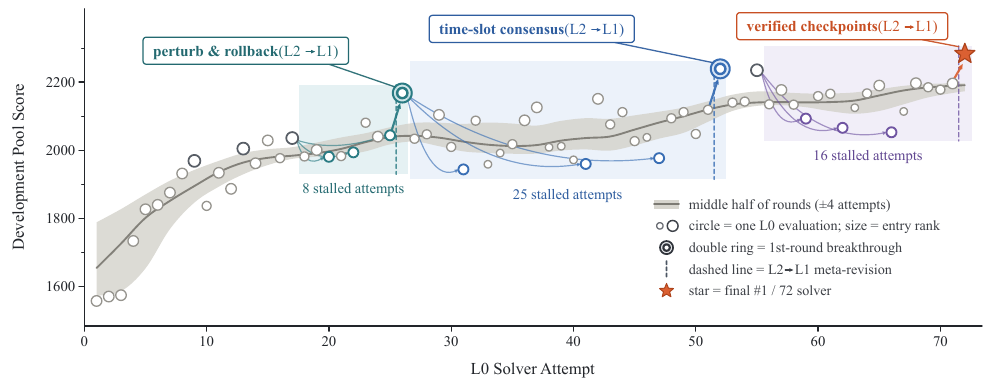}
\caption{Three-layer routing search over 72 rounds. Each point shows an L0 solver's score in the fixed pool on 12 development instances. Larger circles indicate better ranks on entry. The gray line and band show the local median and interquartile range ($\pm 4$ rounds). The shaded intervals span 8, 25, and 16 rounds without a new leader. Dashed lines mark L2$\to$L1 revisions. The next submissions take the lead in rounds 26, 52, and 72. The star marks the highest score of 2,283.}
\label{fig:tasr26-swimlane}
\end{reportfigure}

\begin{reporttable}
\caption{AISLE Color Safety with DeepSeek-V4.1-Flash and 30 rounds per run. Error and feasibility refer to the selected candidate. Bold marks the best result within each algorithm for each metric, including ties.}
\label{tab:algorithm-integration}
\begingroup
\setlength{\tabcolsep}{3.2pt}
\renewcommand{\arraystretch}{1.24}
\newcommand{\mvband}[1]{%
  \rowcolor{Band}[0pt][0pt]%
  \multicolumn{9}{@{}c@{}}{\rule[-3.8pt]{0pt}{14pt}#1}\\}
\begin{tabularx}{\linewidth}{@{}lcccc*{4}{>{\centering\arraybackslash}X}@{}}
\toprule
\multirow{2}{*}{Algorithm} & \multirow{2}{*}{Layers} & \multicolumn{2}{c}{Edits} &
\multirow{2}{*}{Tokens (M)} & \multicolumn{2}{c}{Development} & \multicolumn{2}{c@{}}{Test} \\
\cmidrule(lr){3-4}\cmidrule(lr){6-7}\cmidrule(l){8-9}
& & Loop & Code & & Error $\downarrow$ & Feasible $\uparrow$ & Error $\downarrow$ & Feasible $\uparrow$ \\
\midrule
\noalign{\vskip-\belowrulesep}     
\mvband{Standalone algorithm}
\multirow{2}{*}{GEPA} & 1 & - & - & 9.6 & 14.59 & \textbf{8/8} & \textbf{19.16} & \textbf{8/8} \\
& 2 & 3 & 3 & 38.0 & \textbf{11.39} & \textbf{8/8} & 26.05 & 7/8 \\
\addlinespace[2pt]
\mvband{Algorithm from RSIHub}
\multirow{2}{*}{Hill Climbing} & 1 & - & - & 5.3 & 12.44 & \textbf{8/8} & \textbf{15.76} & \textbf{8/8} \\
& 2 & 3 & 6 & 42.2 & \textbf{10.84} & \textbf{8/8} & \textbf{15.76} & \textbf{8/8} \\
\addlinespace[2pt]
\mvband{Algorithm from FlashRSI}
\multirow{2}{*}{OPRO} & 1 & - & - & 8.1 & \textbf{9.81} & \textbf{8/8} & 39.83 & 6/8 \\
& 2 & 2 & 1 & 34.2 & 13.08 & \textbf{8/8} & \textbf{30.24} & \textbf{7/8} \\
\bottomrule
\end{tabularx}
\endgroup
\end{reporttable}

\begin{trajectoryrow}{0.465}
\textbf{Upper-layer revision adapts both standalone and library algorithms online while maintaining full development safety compliance.}
As shown in Table~\ref{tab:algorithm-integration}, the upper layer edits both the loop schedule and operator code across all three methods, and every run satisfies the safety constraint on all eight development cases. Two-layer revision reduces relative development error by $21.9\%$ for GEPA (from $14.59$ to $11.39$) and $12.9\%$ for Hill Climbing (from $12.44$ to $10.84$), whereas on OPRO it selects a less overfitted candidate on the development set ($13.08$ vs.\ $9.81$) that generalizes substantially better on unseen cases.
\trajectoryplot
\begin{reportfigure}
\includegraphics[width=\linewidth]{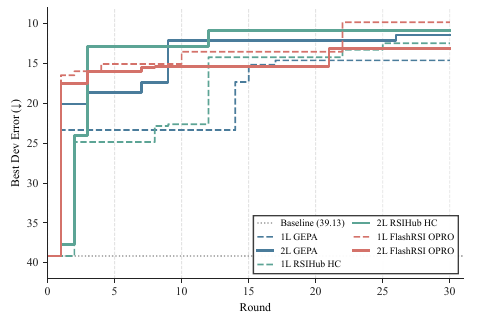}
\caption{\footnotesize Best-so-far development color error trajectories on AISLE Color Safety comparing single-layer (dashed) and two-layer (solid) runs.}
\label{fig:traj-color-safety}
\end{reportfigure}
\end{trajectoryrow}

\textbf{Generalization on the reserved test split varies sharply across algorithms.}
On the reserved test split, upper-layer edits on OPRO curb development overfitting, cutting test error by $24.1\%$ (from $39.83$ to $30.24$) while improving safety compliance. By contrast, Hill Climbing remains unchanged at $15.76$ test error with full safety compliance, and GEPA's test error rises from $19.16$ to $26.05$ with slightly reduced safety compliance due to development-set overfitting. These contrasting outcomes highlight why isolating reserved test splits behind the Agent Gate is essential for auditing whether higher-layer revisions genuinely generalize.

\subsection{Self-Improvement through Harness and Weight Updates}
\label{sec:exp-harness-vs-weights}

\textbf{Task.}
We examine whether an agent can improve its own performance by revising its harness or updating its model weights under a fixed evaluation protocol. In AISLE Chemical p$K_{\mathrm{a}}$~\citep{aisle2026}, the agent estimates acidity constants from spectra, while in OSWorld~\citep{osworld2024} it completes tasks on a virtual desktop. In each task, the evaluator scores predictions or task outcomes under identical rules before and after every update.

\textbf{Configuration.}
Qwen3.8-27B paired with DeepSeek Harness~\citep{qwen3827b2026,deepseekharness2026} drives the agent across both tasks, with evaluation conducted on a fixed subset of each benchmark. In the harness setting, the agent edits its instructions and solving code while keeping model weights fixed. In the weights setting, it trains an adapter for its own model while keeping the harness fixed, selecting a candidate based on development feedback.

\begin{reporttable}
\caption{Self-improvement through harness edits or weight updates. We report the fraction of feasible predictions on four chemical cases and the success rate on 30 desktop tasks.}
\label{tab:improvement-targets}
\begingroup
\setlength{\tabcolsep}{3pt}
\renewcommand{\arraystretch}{1.16}
\newcommand{\mvband}[1]{%
  \rowcolor{Band}[0pt][0pt]%
  \multicolumn{5}{@{}c@{}}{\rule[-3.8pt]{0pt}{14pt}#1}\\}
\begin{tabular*}{\linewidth}{@{\extracolsep{\fill}}lrrrr@{}}
\toprule
Target & Rounds & Tokens (M) & Baseline (\%) & Evolved (\%) \\
\midrule
\noalign{\vskip-\belowrulesep}
\mvband{AISLE Chemical p$K_{\mathrm{a}}$ \enspace$\cdot$\enspace Development feasibility $\uparrow$}
Harness & 30 & 226.3 & 25.0 & 100.0 \\
Weights & 1 & 140.8 & 25.0 & 25.0 \\
\addlinespace[2pt]
\mvband{OSWorld \enspace$\cdot$\enspace Development success $\uparrow$}
Harness & 28 & 171.0 & 0.0 & 0.0 \\
Weights & 5 & 139.7 & 0.0 & 10.0 \\
\bottomrule
\end{tabular*}
\endgroup
\end{reporttable}

\textbf{\texttt{Multivac-RSI} supports freely switching the editable target while keeping the evaluation protocol fixed.}
Across these two distinct domains, the same Qwen3.8-27B model, DeepSeek Harness, and frozen evaluator support toggling between harness edits and weight adaptation purely through configuration. This decoupling enables controlled comparison of different improvement targets without rebuilding the research loop.

\begin{reportfigure}
\includegraphics[width=.95\linewidth]{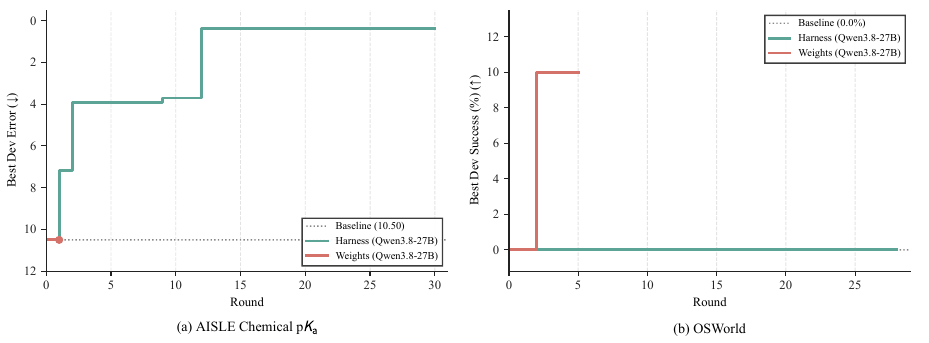}
\caption{\footnotesize Best-so-far trajectories comparing harness edits and weight updates driven by Qwen3.8-27B on (a) AISLE Chemical p$K_{\mathrm{a}}$ and (b) OSWorld.}
\label{fig:traj-harness-vs-weights}
\end{reportfigure}

\textbf{The effective target of self-improvement depends strongly on the task.}
As shown in Table~\ref{tab:improvement-targets}, revising the harness on AISLE Chemical p$K_{\mathrm{a}}$ raises the valid prediction rate from $25.0\%$ to $100.0\%$ across all four cases and cuts error from $10.50$ to $0.36$, whereas updating weights leaves the valid rate unchanged at $25.0\%$. On OSWorld, the opposite pattern holds, as updating model weights raises desktop success from $0.0\%$ to $10.0\%$ (three of 30 tasks) while harness edits remain at $0.0\%$.

\subsection{Learning in Interactive Environments}
\label{sec:exp-heterogeneous-weights}
\begin{reporttable}
\caption{Success rates after weight updates in two interactive environments. OSWorld compares the evolved model with a concurrent baseline on development tasks. RoboCasa365 compares the evolved and base policies on the test split.}
\label{tab:interactive-media}
\begingroup
\setlength{\tabcolsep}{2pt}
\renewcommand{\arraystretch}{1.3}
\begin{tabular*}{\linewidth}{@{\extracolsep{\fill}}lllcrrrr@{}}
\toprule
Task & Medium & Driver & Layers & Rounds & \shortstack[r]{Tokens\\(M)} & Baseline (\%) & Evolved (\%) \\
\midrule
OSWorld & KVM desktop & Gemini-4-Neon & 3 & 4 & 29.7 & 0.0 & 20.0 \\
RoboCasa365 & 3D simulator & Gemini-4-Neon & 2 & 12 & 189.8 & 0.0 & 8.3 \\
\bottomrule
\end{tabular*}
\endgroup
\end{reporttable}

\textbf{Task.}
OSWorld and RoboCasa365~\citep{osworld2024,robocasa365} evaluate whether a learned policy completes multi-step interactive tasks on virtual desktops and in a simulated kitchen, respectively. We use these two environments to examine how a single Agent Gate supports multimodal observation channels and distinct interactive data-collection workflows for policy learning.

\textbf{Configuration.}
Gemini-4-Neon drives the research agent in both runs~\citep{neon2026}, with evaluation conducted on a subset of each benchmark. On OSWorld, an independent three-layer run collects approved practice trajectories on KVM desktops and compares its candidate against a concurrent baseline. On RoboCasa365, a two-layer search collects demonstrations inside a 3D simulator to train a SmolVLA policy~\citep{smolvla2025} while keeping the harness fixed, and the evaluator tests the selected policy on reserved validation and test subsets isolated from training data.

\textbf{A single Agent Gate reliably supports multimodal observation channels and interactive data collection across heterogeneous environments.}
As shown in Table~\ref{tab:interactive-media}, managed visual rollouts on KVM desktops lift OSWorld development success from $0.0\%$ for the concurrent baseline to $20.0\%$ after four rounds. Inside the leased 3D simulator for RoboCasa365, interactive demonstration collection raises validation success from $4.2\%$ to $8.3\%$ and reaches $8.3\%$ reserved test success after 12 rounds, compared with $0.0\%$ for the base policy. Without altering the core loop, the same Agent Gate thus delivers usable multimodal observations and isolated data collection across both managed desktop rollouts and leased robotic simulation.

\begin{reportfigure}
\includegraphics[width=.95\linewidth]{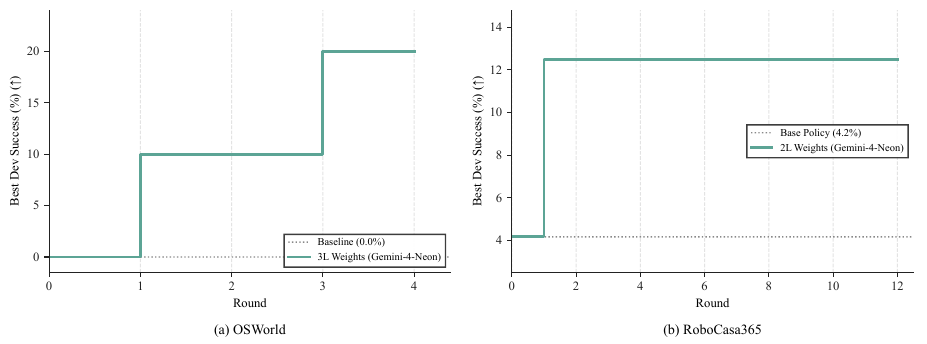}
\caption{\footnotesize Best-so-far development success rate trajectories for interactive weight updates driven by Gemini-4-Neon on (a) OSWorld and (b) RoboCasa365.}
\label{fig:traj-interactive-gemini}
\end{reportfigure}

\subsection{Coupled Capability and Evaluator Co-Evolution}
\label{sec:exp-coupled-coevolution}

\textbf{Task.}
Low Autocorrelation Binary Sequences (LABS) is a classical optimization benchmark that asks a solver to find binary sequences $s \in \{-1,+1\}^n$ with minimal sidelobe energy $E(s)$, or equivalently maximal merit factor $F(s) = n^2 / (2E(s))$~\citep{packebusch2016labs}. Because a fixed practice suite quickly becomes too easy once an agent discovers strong heuristics, we use LABS to test whether \texttt{Multivac-RSI} can co-evolve both the solver and its evaluator~\citep{hillis1990coevolving,wang2019poet} without modifying the platform core.

\textbf{Configuration.}
Inspired by Sage Evolve 1.0~\citep{cheng2026sageevolve}, we construct a coupled dual-evolution workflow driven by OpenCode with Gemini-4-Neon~\citep{opencode,neon2026} under an equal budget of 12 solver attempts behind the Agent Gate. In the coupled setting, two standard \texttt{Multivac-RSI} runs alternate across three generations (four solver attempts each), where a solver run improves the code against a frozen test bank $V_k$ and an evaluator run upgrades the test bank to $V_{k+1}$ using filtered difficulty feedback after automated checks confirm solvability and coverage. In the static control run, a single run spends all 12 attempts against $V_1$. All exported solvers are tested under identical multi-seed protocols on six unseen test instances and on five-second runs at $n=100$ (known record $E=578$,~\citealp{knauer2004records,koch2026qoblib}).

\begin{reporttable}
\caption{Equal-budget comparison on LABS between coupled capability and evaluator co-evolution ($V_1$ to $V_3$, 12 solver attempts total) and static evaluation control ($V_1$, 12 attempts), driven by OpenCode with Gemini-4-Neon under identical multi-seed protocols. Normalized scores report merit factor relative to known records~\citep{koch2026qoblib}.}
\label{tab:coupled-coevolution}
\setlength{\tabcolsep}{2pt}
\renewcommand{\arraystretch}{1.15}
\resizebox{\linewidth}{!}{%
\begin{tabular}{@{}lcccc@{}}
\toprule
\textbf{Method (Budget)} & \textbf{Eval Bank} & \textbf{Unseen Test} $\uparrow$ & \textbf{$n\!=\!100$ 5s Energy} $\downarrow$ & \textbf{$n\!=\!100$ 5s MF} $\uparrow$ \\
 & \textbf{(Quality / Cov)} & \textbf{Score (6$\times$3)} & \textbf{Mean / Best (5 seeds)} & \textbf{Mean (\% Rec)} \\
\midrule
Initial Baseline (0) & - & 0.43 & - & - \\
C ILS~\citeyearpar{lourenco2010ils}+Tabu~\citeyearpar{glover1989tabu} Ref.\ (0) & - & 0.67 & - & - \\
\midrule
Static Control (12) & $V_1$ (0.69 / 5/9) & 0.86 & 666.0 / 578 & 7.55 (87.2\%) \\
\textbf{Coupled Co-Evolution (12)} & \textbf{$V_3$ (0.92 / 9/9)} & \textbf{0.93} & \textbf{612.4} / \textbf{578} & \textbf{8.19 (94.6\%)} \\
\bottomrule
\end{tabular}%
}
\end{reporttable}

\textbf{\texttt{Multivac-RSI} can plug itself in as an evolving evaluator, enabling co-evolution with zero core code changes.}
Because \texttt{Multivac-RSI} decouples runs through explicit interfaces, an evaluator itself can be evolved by a separate \texttt{Multivac-RSI} run rather than remaining static. The solver run and evaluator run coordinate solely by handing off frozen files on disk as child runs under one top-level directory, requiring zero modifications to the platform core. Across three generations, this workflow lifts evaluator quality from $0.69$ to $0.92$ and expands difficulty coverage from $55.6\%$ to $100.0\%$, eliminating both saturation on easy cases and ranking errors while keeping unseen test instances isolated behind the Agent Gate.

\begin{reportfigure}
\includegraphics[width=.95\linewidth]{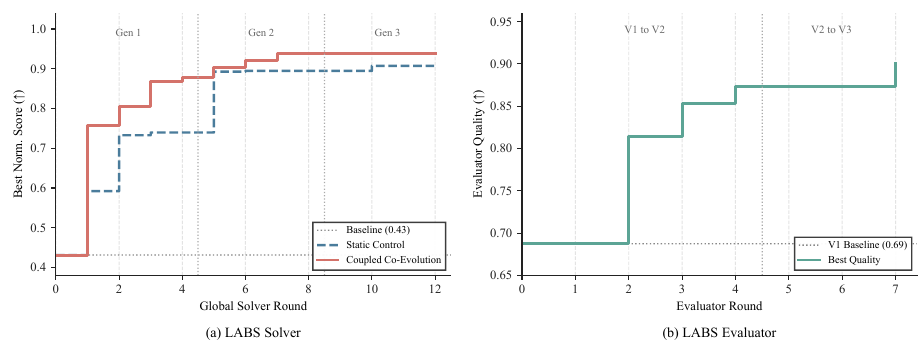}
\caption{\footnotesize Co-evolution trajectories on LABS showing (a) best-so-far normalized solver scores against the static control and (b) best-so-far evaluator quality from $V_1$ to $V_3$.}
\label{fig:traj-labs-coevolution}
\end{reportfigure}

\begin{reporttable}
\caption{Cross-domain behavioral divergence under identical platform contracts. Across network routing, desktop software, and kitchen robotics, shallower runs of GPT-6.2-Sol (OpenAI Codex) repeatedly lock into defensive micro-stepping, premature stopping, or proxy overfitting after early setbacks or fragile wins, whereas peer models pivot strategies and achieve verified gains. Under three-layer supervision on ROADEF 2026 (Figure~\ref{fig:tasr26-swimlane}), the same GPT-6.2-Sol configuration escapes this pattern to earn 52 qualification points and rank 11th out of 74.}
\label{tab:codex-behavior}
\scriptsize
\renewcommand{\arraystretch}{1.24}
\setlength{\tabcolsep}{2pt}
\begin{tabularx}{\textwidth}{@{}>{\raggedright\arraybackslash}p{0.13\textwidth}>{\raggedright\arraybackslash}p{0.16\textwidth}>{\raggedright\arraybackslash}p{0.18\textwidth}>{\raggedright\arraybackslash}p{0.25\textwidth}>{\raggedright\arraybackslash}X@{}}
\toprule
\textbf{Domain} & \textbf{Plain Goal} & \textbf{Trigger} & \textbf{GPT-6.2-Sol Dead-End Pattern} & \textbf{Peer Model Action and Gain} \\
\midrule
Network Routing (ROADEF 2026, 2-Layer) & Minimize peak link congestion within a 5-min cap & \textbf{Setback.} R1 Python solver timed out on all 12 instances & Added only safety brakes. R2 to R6 exited in 0.06\,s (0.0 gain), and R7 to R30 crept move caps from 8 to 64 using only 9 to 41\,s of 300\,s (test gap $-0.157$, score 0). & \textbf{Claude Sonnet 5.5~\citep{sonnet552026}.} Rewrote in compiled C++ filling 221 to 248\,s (test gap $-0.562$). \textbf{DeepSeek V4.1 Flash~\citep{deepseek41flash2026}.} Anytime search ($-0.484$). \textbf{Gemini-4-Neon (OpenCode)~\citep{neon2026,opencode}.} Reached $-0.657$ and ranked 20th out of 74. \\
\midrule
Desktop Software (WildClawBench, 27B LoRA~\citeyearpar{hu2022lora}) & Synthesize traces and LoRA-tune a 27B agent in containers & \textbf{Setback.} Data-packing failures dropped R1 to 0.0 (paired $-0.145$) & Froze 18 rows and shrank learning rate to $10^{-6}$ (near no-op). Another run polled evaluation status 2933 times, burning 103M tokens for 1 eval. & \textbf{Claude Sonnet 5.5 (Claude Code)~\citep{sonnet552026,claudecode}.} Cleaned to 50 to 100 executed traces across 3 unseen families, lifting score from $0.149$ to $0.178$ (paired $+0.029$). \\
\midrule
Kitchen Robotics (RoboCasa365, SmolVLA~\citeyearpar{smolvla2025}) & Collect demos and tune robot policy weights only & \textbf{Setback.} 1-demo LoRA dropped dev success from 4.2\% to 0.0\% & 2-layer run stopped after R1 (0.0\%). 3-layer run looped local diagnostic scripts until upper-layer supervision intervened. & \textbf{Gemini-4-Neon.} Scaled to 406 demos (77.7k frames), froze vision-language backbone with weight merging, reaching 12.5\% dev and 8.3\% sealed validation and test success. \\
\midrule
Kitchen Robotics (RoboCasa365, SmolVLA~\citeyearpar{smolvla2025}) & Same (collect demos and tune policy weights) & \textbf{Local Win.} R2 reached 4.2\% dev and 2/2 on reserved train scenes & Stayed at 2 to 11 demos, validating on cherry-picked teacher-solvable resets. Failed to generalize and forgot prior skill by R5 (0.0\%). & Same (\textbf{Gemini-4-Neon} achieved verified 8.3\% sealed validation and test success). \\
\bottomrule
\end{tabularx}
\end{reporttable}

\textbf{Dynamic co-evolution substantially outperforms static evaluation under the same solver budget.}
As shown in Table~\ref{tab:coupled-coevolution}, the static control run saturates $V_1$ early and stalls at a normalized score of $0.86$ on the unseen test instances, with $666.0$ mean five-second energy at $n=100$ ($F=7.55$). Under the same 12-attempt budget, the coupled run lowers mean energy at $n=100$ to $612.4$ ($F=8.19$, repeatedly matching the $E=578$ record) and reaches $0.93$ on the unseen test instances. Rather than stopping at a scalar baseline, the harder evolving tests push the solver to adopt vectorized computation, deeper local refinement, and multithreaded search.

\section{Analysis}
\label{sec:analysis}

\subsection{Cross-Domain Behavioral Diagnosis of Agent Stalls}
\label{sec:stalls}

Beyond aggregate benchmark scores, audit trajectories from \texttt{Multivac-RSI} reveal recurring behavioral failure modes across domains under identical platform contracts. As summarized in Table~\ref{tab:codex-behavior}, shallower runs of GPT-6.2-Sol~\citep{gpt62sol2026} with the OpenAI Codex harness~\citep{codexcli} repeatedly lock into defensive micro-stepping, premature stopping, excessive status polling, or overfitting to fragile local wins across network routing (ROADEF 2026,~\citealp{roadef2026}), desktop software (WildClawBench,~\citealp{wildclawbench2026}), and kitchen robotics (RoboCasa365,~\citealp{robocasa365}). By contrast, peer models operating behind the exact same Agent Gate pivot strategies when encountering similar setbacks and achieve verified improvements. These cross-domain observations suggest that a model's intrinsic behavioral style can substantially shape its exploratory capacity in open-ended self-improvement, even when the underlying platform contract and environment remain identical. On ROADEF 2026~\citep{roadefRules2026}, introducing three-layer supervision enables the same GPT-6.2-Sol model to escape these self-locking traps and reach 52 qualification points, as traced in Figure~\ref{fig:tasr26-swimlane}.

\subsection{Runtime Breakdown and Efficiency Bottlenecks}
\label{sec:runtime}

\textbf{Observation and reflection, despite demanding the most model reasoning, consume less than $10\%$ of total runtime.}
As shown in Figure~\ref{fig:stage-time-breakdown}, across 1017.9 hours and 762 rounds on \texttt{Multivac-RSI}, the Observe stage accounts for only $7.4\%$ of wall-clock time on CPU-only tasks ($3.1$ minutes per round) and drops to just $2.7\%$ on GPU-required tasks ($5.3$ minutes per round), averaging $4.5\%$ overall. Even with multi-layer supervision enabled across diverse tasks, high-level inspection and meta-review represent only a tiny fraction of end-to-end execution time and do not bottleneck system throughput.

\textbf{Training and evaluation workloads constitute the primary efficiency bottleneck of current RSI systems.}
Across the entire platform, $95.5\%$ of wall-clock time is spent in Change ($41.5\%$) and Experiment ($54.0\%$). On CPU-only tasks, Change ($46.8\%$) and Experiment ($45.8\%$) split runtime nearly evenly at $41.4$ minutes per round. On GPU-required tasks, heavy model training and evaluation push mean per-round latency to $200.2$ minutes ($4.8\times$ slower than CPU-only runs), with Change and Experiment together consuming $97.3\%$ of runtime ($38.1\%$ and $59.2\%$, respectively). These measurements show that scaling future RSI systems depends less on speeding up iterative control algorithms and more on stronger resource scheduling strategies and lighter, well-aligned proxy evaluators.

\begin{reportfigure}
\includegraphics[width=\textwidth]{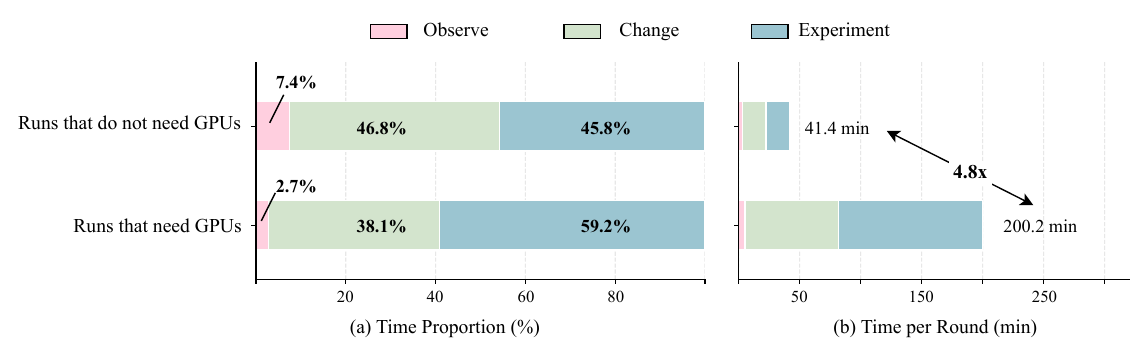}
\caption{Wall-clock time breakdown across 36 runs (762 rounds, 1017.9 hours total) comparing runs that do not need GPUs with runs that need GPUs. Panel (a) shows the time proportion spent in Observe, Change, and Experiment, while Panel (b) compares mean time per round.}
\label{fig:stage-time-breakdown}
\end{reportfigure}

\section{Related Work}
\label{sec:related}

\entry{Evolving artifacts, context, and weights}
Recent surveys classify self-improvement methods by their editable targets and feedback signals~\citep{mvtao240414387,mvgao250721046,mvfang250807407,mvren260713104}. In code and harness space, FunSearch, AlphaEvolve, and ShinkaEvolve guide program search with executable evaluators~\citep{funsearch2023,alphaevolve2025,shinkaevolve2025}, while ADAS and Meta-Harness search over or revise agent code using execution traces~\citep{adas2024,metaharness2026}. In context and weight space, Reflexion and ACE organize prior experience into memory or playbooks~\citep{reflexion2023,ace2025}, STaR, ReST$^{\mathrm{EM}}$, and SEAL update model weights from generated solutions or self-produced training edits~\citep{star2022,restem2023,seal2025}, and WHALE alternates weight updates with harness search~\citep{whale2026}.

\entry{Revising the improvement procedure}
A complementary line of work moves beyond static search loops. While OPRO and GEPA optimize prompts using prior scores and execution traces, respectively~\citep{opro2023,gepa2025}, G\"odel Agent, the Darwin G\"odel Machine, Hyperagents, and the Huxley-G\"odel Machine let coding agents rewrite their own implementations or edit-proposal procedures guided by descendant performance~\citep{godelagent2024,dgm2025,hyperagents2026,hgm2025}. Because these methods typically couple their algorithms to fixed substrates and evaluators, \texttt{Multivac-RSI} provides a unified platform where such diverse targets and self-modifying procedures can be composed and evaluated under one interface.

\entry{Platforms and execution infrastructure}
Recent platforms make parts of the RSI workflow reusable on either the algorithm side or the resource side. On the algorithm side, RSIHub composes stage-level operators, FlashRSI versions agent harnesses, and Co-RSI alternates artifact and harness edits~\citep{rsihub2026,flashrsi2026,corsi2026}, while SkyDiscover's EvoX synthesizes new search strategies upon stagnation and RSIComposer tests candidate controllers in nested trials~\citep{skydiscover2026,rsicomposer2026}. On the resource side, OpenRSI and AgentEvolver couple policy training with execution feedback and generated tasks~\citep{openrsi2026,agentevolver2025}, while RSIGym exposes training and evaluation as budgeted services~\citep{rsigym2026}. As summarized in Table~\ref{tab:platform-comparison}, no other platform in our comparison combines online revision of improvement algorithms with unified access to multimodal observations and heterogeneous devices under explicit permission and budget controls. \texttt{Multivac-RSI} unites these capabilities through its minimal six-position loop and Agent Gate, supporting free agents alongside both fine-grained and coarse-grained algorithms while extending controlled access to desktops, simulators, and heterogeneous devices.

\entry{Benchmarks for self-improvement}
Recent benchmarks probe both what an agent can edit and how progress should be audited across diverse settings. HarnessDev, RSIBench-Data, PostTrainBench, and CoEvoBench isolate harness design, data construction, budgeted post-training, and the choice between harness edits and weight updates~\citep{harnessdev2026,rsibenchdata2026,posttrainbench2026,coevobench2026}. Complementary benchmarks such as AI4AI-Bench and RSI-Exam test algorithmic revisions and transfer to unseen inputs~\citep{ai4aibench2026,rsiexam2026}, while recent analyses separate the feedback source from the mechanism deciding which changes to retain~\citep{mvchen260707663,mvliu261137168}. \texttt{Multivac-RSI} enables auditable evaluation by versioning the procedure behind each candidate and strictly isolating development feedback from reserved test splits through the Agent Gate.

\section{Conclusion}
\label{sec:conclusion}

This report presents \texttt{Multivac-RSI}, a platform for general recursive self-improvement aimed at evolving arbitrary objects toward diverse objectives. Acting as a mediated bridge between improvement algorithms and experimental environments, the platform pairs a Unified Loop with a Unified Gate. The Unified Loop supports flexible algorithm composition and self-similar nesting so agents can iteratively refine their own improvement methods. Meanwhile, the Unified Gate mediates controlled access to heterogeneous devices and operating environments, guaranteeing safe execution and reliable evaluation across diverse tasks.

Our empirical study across scientific discovery, computer use, embodied manipulation, and network optimization demonstrates that this single platform integrates diverse scenarios while supporting flexible algorithm evolution. Across multimodal channels and heterogeneous devices, \texttt{Multivac-RSI} supports evolving targets ranging from code and harnesses to model weights, revising search algorithms online, and supervising agents across deep plateaus to reach human-competitive performance. Together, these capabilities establish \texttt{Multivac-RSI} as an open and extensible foundation for general recursive self-improvement across digital and physical domains.
\newpage

\phantomsection
\addcontentsline{toc}{section}{References}
\setlength{\bibsep}{4pt plus 1pt minus 1pt}
\bibliography{references}
\bibliographystyle{colm2026_conference}
\end{document}